\documentclass[11pt]{article}
\usepackage[a4paper,margin=1in]{geometry}
\usepackage{amsmath,amssymb,amsthm,mathtools}
\usepackage{hyperref}
\usepackage{enumitem}
\usepackage{microtype}
\usepackage{graphicx,booktabs,multirow,float,xcolor}
\usepackage{algorithm}
\usepackage[noend]{algpseudocode}
\usepackage[numbers,square,sort&compress]{natbib}
\hypersetup{pdftitle={ReCarve: Exact Unlearning When Shards Are Carved from the Data},
  pdfauthor={Md Kamran S Rashid and Malay Bhattacharyya}}

\title{ReCarve: Exact Unlearning When Shards Are\\
Carved from the Data}
\author{Md Kamran S Rashid\\
  \normalsize CHRIST (Deemed to be University), Bengaluru
  \and Malay Bhattacharyya\\
  \normalsize Indian Statistical Institute, Kolkata}
\date{31 December 2026}

\newtheorem{theorem}{Theorem}[section]
\newtheorem{lemma}[theorem]{Lemma}
\newtheorem{proposition}[theorem]{Proposition}

\theoremstyle{definition}
\newtheorem{definition}[theorem]{Definition}
\theoremstyle{remark}


\newcommand{\rc}{\textsc{ReCarve}}
\newcommand{\Pp}{\mathcal{P}}
\newcommand{\Aa}{\mathcal{A}}
\newcommand{\R}{\mathbb{R}}
\newcommand{\norm}[1]{\lVert #1 \rVert}

\begin{document}
\maketitle

\begin{abstract}
Machine unlearning removes the influence of specific training records from a model. Exact unlearning requires the result to equal a model retrained from scratch without them. To avoid full retraining, sharded methods such as SISA split the data into shards, train one model per shard, and retrain only the affected shard. This is exact because the partition is fixed in advance. Many systems, however, derive it from the data, by clustering records or by segmenting a stream when incoming data changes. We show that exactness then fails: deleting one record can change the partition retraining would produce. Exact unlearning thus requires a further condition, structural retrain-equivalence: after each deletion, the partition must also match the one retraining would produce. We propose \rc{}, which recomputes the partition after every deletion from stored summary statistics instead of raw data. For a stream of $T$ steps with $d$ features, segmented by a novelty trigger, it stores only each step's sum and count, $O(Td)$ numbers however many samples each step contains; with nearest-class-mean models over $c$ classes it recovers the retrained model from $O(Tcd)$ numbers. We also prove that, in exact arithmetic and the worst case, any method that always returns the correct partition must store $\Omega(Td)$ bits. In more than 170,000 deletions on four benchmarks, \rc{} always returns the correct partition, whereas shard-only retraining gets it wrong on up to 10.6\% of them. With nearest-class-mean models, \rc{} matches full retraining on all 3,600 deletions tested, up to rounding error. The problem is not limited to streams: in a re-implementation of the clustering step of a published sharding system, at least 99 of 100 deletions of one subject's records changed the partition in all six pipeline variants.
\end{abstract}


\section{Introduction}

\begin{figure*}[t]
\centering
\includegraphics[width=\textwidth]{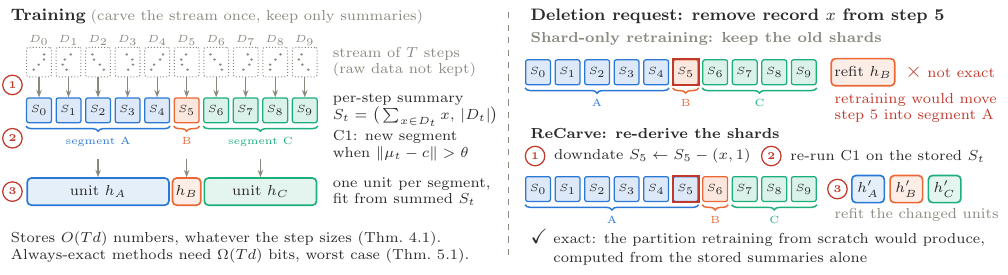}
\caption{Overview of \rc{}. \emph{Left:} \textcircled{\scriptsize 1}~each step
is reduced to its sum and count $S_t$; \textcircled{\scriptsize 2}~the novelty
trigger C1 carves the steps into segments; \textcircled{\scriptsize 3}~one unit is
fit per segment from summed statistics. \emph{Right:} a deletion from step~5
(run with our C1 code in Figure~\ref{fig:toy}, Appendix~\ref{app:toy}).
Shard-only retraining keeps the old segments, though retraining would merge
step~5 into~A; \rc{} recovers the retrained partition from the summaries alone.}
\label{fig:overview}
\end{figure*}

Machine unlearning asks a deployed model to forget specific training records
\citep{cao2015forget,bourtoule2021sisa}. Its strongest form, \emph{exact}
unlearning, requires the model returned after a deletion to be identical to the
model that retraining from scratch on the retained data would produce. Full
retraining is the trivial way to achieve this; the standard way to make it
cheap is sharding \citep{bourtoule2021sisa}: partition the training set into
disjoint shards, fit one model per shard, aggregate, and on a deletion retrain
only the shard that held the record. The guarantee is exact because the
partition is fixed in advance and does not depend on the data.

A growing number of systems compute the partition \emph{from} the data:
Gaussian-mixture clustering of mobility logs
\citep{yonekura2025mobtext}, community detection or embedding clustering of a
graph \citep{chen2022grapheraser}, spectral clustering of a spatiotemporal
graph \citep{guo2026islenet}, adaptive clustering by example diversity
\citep{xu2025lmeraser}, or a trigger that decides where one model of a stream
ends and the next begins. These systems keep the partition fixed when a record
is deleted; the exception is LMEraser, which clusters a random sample and
re-clusters only if a deleted record was in it.

This is not exact. Retraining from scratch would derive the partition again
from the retained data, and without the deleted record the derivation can draw
different boundaries. The units on either side of a moved boundary would then
be fit to different records (Figure~\ref{fig:overview}). Shard-only retraining
keeps the old boundaries, so the model it returns is exact only \emph{with
respect to a partition that retraining would not have chosen}. The issue has been noticed:
\citet{chen2022grapheraser} state that ``the shard models are
deterministically unlearned but the clustering (graph partition) is not'' and
call their method approximate, defending the fixed partition as a
preprocessing step. For recommendation, \citet{alshabanah2025metalearn}
observe that shards built from a pretrained model's embeddings still carry
information about deleted records unless the data are repartitioned, and
return to random shards. Others claim exactness; one recent system defines
unlearning as exact when the result matches retraining ``under the same
partition'' \citep{guo2026islenet}, a definition that cannot detect the
failure. Where the problem has been solved, it has been solved one model family
at a time and at a price: DaRE forests \citep{brophy2021dare} are exact under
data-derived split thresholds but keep the training instances at the leaves,
and quantized $k$-means \citep{ginart2019making} changes the model and
retrains from scratch when a stability check fails, with exactness in
distribution.

\paragraph{Contributions.}
\begin{itemize}\itemsep1pt
\item \textbf{The missing requirement.} We define \emph{structural
retrain-equivalence} (SRE): after a deletion, the partition in force must be
the one that retraining on the retained data would produce
(Definition~\ref{def:sre}). Exactness of the units alone is not enough;
shard-only retraining violates SRE whenever a deletion moves the partition
(Proposition~\ref{prop:break}).
\item \textbf{\rc{}}, which recomputes (``recarves'') the partition after
each deletion from small per-step summaries of the data instead of the data
itself (Algorithm~\ref{alg:recarve}). For the novelty
trigger it needs $T(d+1)$ numbers, independent of the number of samples per
step; with nearest-class-mean units it recovers the full retrained model from
$Tc(d+1)$ numbers without keeping any training data (Theorem~\ref{thm:upper}).
\item \textbf{A lower bound.} In exact arithmetic, any mechanism that always
returns the retrained partition after a single deletion must store $\Omega(Td)$ bits in the worst
case, for a fixed threshold and for the 90th-percentile threshold the trigger
derives from the data (Theorem~\ref{thm:lower}). We also show that the bound
does \emph{not} extend to every data-derived threshold.
\item \textbf{Measurements.} Over 172,800 deletions on four benchmarks (72,000
on streams in arrival order, 100,800 on shuffled streams with planted drift),
\rc{} returns the retrained partition on every deletion, while
shard-only retraining is wrong on up to 10.6\% of them. We also measure how
this rate scales with step size, what the error costs in accuracy, and
whether published clustering-based sharding has the same problem.
\end{itemize}

\section{Setup}\label{sec:setup}

\paragraph{Streams and requests.} A stream $D=(D_0,\dots,D_{T-1})$ is a
sequence of non-empty finite multisets of labelled records $(x,y)$ with
$x\in\R^d$ and $y\in\{1,\dots,c\}$. The step mean is
$\mu_t=\frac{1}{|D_t|}\sum_{(x,y)\in D_t}x$. A deletion request is a pair
$r=(t,(x,y))$ with $(x,y)\in D_t$; $D\setminus r$ removes one occurrence of it
from $D_t$. We study single deletions; a mechanism that handles sequences must
handle the first one.

\paragraph{Partitions and models.} A \emph{partition policy} $\pi$ maps $D$ to
a partition $\Pp_\pi(D)$ of $\{0,\dots,T-1\}$ into contiguous segments. A
learner fits one \emph{unit} per segment on that segment's records, and
predictions aggregate recent units. We write $\Aa(D)$ for the whole pipeline,
\emph{including} the derivation of $\Pp_\pi(D)$.

\begin{definition}[Retrain-equivalence]\label{def:sre}
A mechanism with state $\sigma(D)$ and update rule $U$ is
\emph{retrain-equivalent} if $U(\sigma(D),r)=\Aa(D\setminus r)$ for every
stream $D$ and every valid request $r$: the same partition and the same
units. It is \emph{structurally retrain-equivalent} (SRE) if it returns
$\Pp_\pi(D\setminus r)$.
\end{definition}

In words, retrain-equivalence asks for the retrained model itself; SRE asks
only that the partition be the one retraining would choose, which is the part
that sharding over data-derived partitions leaves out.
\emph{Shard-only retraining} keeps $\Pp_\pi(D)$ and refits the unit containing
the deleted record. It satisfies the weaker condition in which $\Aa$ is
replaced by ``refit within $\Pp_\pi(D)$'', which is the condition some systems
write into their definition of exactness.\footnote{The term \emph{retrain
equivalence} is also used by \citet{yu2025impossibility}, who show that local
unlearning cannot match retraining in multi-stage training because the outcome
depends on stage order. Their stages are fixed by the practitioner; ours are
derived from the data.}

\paragraph{Two partition policies.} Both policies split a stream into
segments where the data appear to change. \emph{C1, novelty trigger.} The
policy scans $t=0,\dots,T-1$ keeping an open segment that starts at $s$ and a
list of the centroids of segments already closed (``finalised''). Step $t>s$ is \emph{novel} if
$\norm{\mu_t-\bar\mu_{s:t}}>\theta$, where $\bar\mu_{s:t}$ is the mean of
$\mu_s,\dots,\mu_{t-1}$, or if finalised centroids exist and $\mu_t$ is
farther than $\theta$ from all of them. A novel step closes the open segment,
finalises its centroid and opens a new segment at $t$ (full pseudocode in
Appendix~\ref{app:defs}). The threshold is either a fixed $\tau$ or the
data-derived $\hat\tau(D)$, the 90th percentile (linear interpolation) of the
list of $T-1$ adjacent distances $\norm{\mu_{k+1}-\mu_k}$. Because
$\hat\tau$ is computed from the whole stream, C1 is an offline segmentation.
This matters for unlearning: a deletion changes $\hat\tau$, and through it
can move a boundary anywhere in the stream, even one that lies \emph{before}
the deleted step.

\emph{C2, loss-based trigger.} An ADWIN-style two-window test
\citep{bifet2007adwin} on the held-out squared loss of the open segment's
ridge unit. The loss is computed exactly from per-step second moments, so C2
needs per-step Gram matrices but no stored samples. C2 was designed as a drift
detector; \S\ref{sec:instruments} shows that it is not a reliable one, so we
call it loss-based.

Neither policy is monotone: a deletion can create, remove or move boundaries.
\citet{lu2025system} flag non-monotone selection rules as the hard case and
leave them open.

\section{Data-derived partitions break exactness}\label{sec:break}

\begin{proposition}\label{prop:break}
Let $\pi$ be any partition policy and suppose $\Pp_\pi(D\setminus
r)\ne\Pp_\pi(D)$ for some stream $D$ and request $r$. Then shard-only
retraining violates SRE at $(D,r)$, and it violates retrain-equivalence
whenever the two partitions induce different models.
\end{proposition}

The statement follows directly from Definition~\ref{def:sre}. The question
that matters is how often a single deletion moves the partition in practice,
and what that costs; \S\ref{sec:experiments} measures both. It does not require non-monotonicity: a monotone policy that merges
segments after a deletion is no safer. The mechanism generalises the
observation of \citet{suriyakumar2022algorithms} for data-dependent
hyperparameter selection from scalar-valued to structure-valued choices, and
it answers the preprocessing defence: deriving the partition cannot be treated
as harmless preprocessing when it decides which records each model is fit
to.

\section{ReCarve}\label{sec:recarve}

The fix is to re-derive the partition after every deletion, as retraining
would, but without the data. This is possible because a policy such as C1
never looks at individual records: it reads only a summary of each step (here,
its mean). If that summary is stored, and can be updated exactly when a record
is removed, the partition retraining would choose can be recomputed from the
summaries alone. Formally, a per-step statistic
$S(D)=(S_0,\dots,S_{T-1})$ is \emph{policy-sufficient} for $\pi$ if
$\Pp_\pi(D)$ is a function of $S(D)$, and it admits \emph{exact downdate} if
$S_t(D_t\setminus\{(x,y)\})$ is a function of $S_t(D_t)$ and $(x,y)$.
In plain terms, the statistic contains everything the policy needs, and
removing a record from it requires only that record. \rc{}
(Algorithm~\ref{alg:recarve}) stores such a statistic, updates one step on each
deletion, re-runs the policy, and refits the affected units from the summed
statistics.

\begin{algorithm}[t]
\caption{\rc{}: answering a deletion request}\label{alg:recarve}
\begin{algorithmic}[1]
\Require per-step statistics $S_0,\dots,S_{T-1}$; policy $\pi$; current
partition $\Pp$ and units $\{\theta_s\}_{s\in\Pp}$; request $(t,(x,y))$
\State $S_t\gets\textsc{Downdate}(S_t,(x,y))$ \Comment{exact}
\State $\mu_u\gets\textsc{Mean}(S_u)$ for all $u$
\State $\Pp'\gets\pi(\mu_0,\dots,\mu_{T-1})$ \Comment{re-derive}
\For{each segment $s\in\Pp'$ with $s\notin\Pp$ or $t\in s$}
\State $\theta_s\gets\textsc{Fit}\big(\sum_{u\in s}S_u\big)$
\EndFor
\State \Return $\Pp'$ and the units $\{\theta_s\}_{s\in\Pp'}$ \Comment{others reused}
\end{algorithmic}
\end{algorithm}

\begin{theorem}[\rc{} is exact]\label{thm:upper}
\textbf{(a)} For C1, with a fixed threshold or with $\hat\tau$, the per-step
sums and counts $\{\sum_{(x,y)\in D_t}x,\ |D_t|\}_{t<T}$, i.e.\ $T(d+1)$
numbers, are policy-sufficient and admit exact downdate. \rc{} with this
statistic is SRE for every deletion that leaves its step non-empty, and its
state does not depend on the number of samples per step.\\
\textbf{(b)} If each unit is a nearest-class-mean classifier (predict the class
whose mean in the segment is closest, over the classes present), the per-step
class sums and counts $\{\sum_{(x,y)\in D_t,y=k}x,\ n_{t,k}\}_{t<T,k\le c}$,
i.e.\ $Tc(d+1)$ numbers, suffice for retrain-equivalence of the full model.
No training data is retained.
\end{theorem}

\emph{Proof sketch.} C1 reads only the step means, and each mean is a sum
divided by a count; deleting $(x,y)$ from step $t$ subtracts $x$ from the sum
and $1$ from the count. The threshold
$\hat\tau$ is a function of the means. For (b), the step sums are the class
sums summed over $k$, so the same statistic gives the partition, and a
segment's class means are ratios of class sums and counts summed over the
segment's steps. The full proof is in Appendix~\ref{app:thm1}. \hfill$\square$

\paragraph{What the statistic does not give.} Sums and counts determine the
partition but not an arbitrary learner's refit: two streams can share every
step's sum and count and still give different ridge weights. Ridge units can be
refit from per-step second moments, $O(T(d^2+dc))$ numbers; exact unlearning of
a \emph{single} ridge head from such sufficient statistics is known
\citep{huang2025acu,quan2026exact}, and \rc{} adds the structure layer on top.
The statistics we use give upper bounds of $0$ numbers for a fixed schedule,
$O(Td)$ for C1 and $O(Td^2)$ for C2; end to end, $O(Tcd)$ for C1 with
class-mean units and $O(Td^2)$ for C1 or C2 with ridge units. Of these, only the
C1 partition also has a lower bound (\S\ref{sec:lower}). Clustering policies such as Lloyd's algorithm or EM have no
known small policy-sufficient statistic; we leave them open.

\paragraph{Cost and comparison.} For C1 a deletion costs one statistic update
and one pass of the policy over $T$ step means, independent of the number of
samples; for C2 the pass also solves one $d\times d$ system per step.
DaRE \citep{brophy2021dare} is exact under data-derived structure at
$O(k\tilde p2^{d_{\max}}B+NB)$ space for $B$ trees of depth at most
$d_{\max}$ on $N$ training records, with $\tilde p$ candidate attributes per
node and $k$ candidate thresholds per attribute, and it retains the training
data; \rc{} retains none.

\section{A lower bound}\label{sec:lower}

Theorem~\ref{thm:upper} stores $T(d+1)$ numbers. How much memory is
unavoidable for any mechanism? We show that, in the worst case, every mechanism
that always returns the correct partition must keep $\Omega(Td)$ bits. To make this
precise, a deterministic mechanism is a pair $(\sigma,A)$: $\sigma$ maps a stream to a
finite bit string, and $A$ maps a bit string and a request to a partition,
with unbounded computation. It is SRE for a partition rule $P$ on a family
$\mathcal F$ if $A(\sigma(D),r)=P(D\setminus r)$ for every $D\in\mathcal F$
and every request $r$ valid for $D$. A randomised mechanism that is always
correct is covered for every fixing of its coins. Arithmetic is exact.

\begin{theorem}[Lower bound]\label{thm:lower}
Let $T\ge2$, $\tau>0$ and let $m\ge d+2$ be an integer.\\
\textbf{(a) Fixed threshold.} For $d\ge1$ there is a family of exactly
$2^{(T-1)d}$ distinct streams, each with $T$ steps of $m$ records, such that
every mechanism that is SRE for C1 with threshold $\tau$ on the family has
$\max_D|\sigma(D)|\ge(T-1)d$. If the states form a prefix-free code, their
average length is also at least $(T-1)d$.\\
\textbf{(b) 90th-percentile threshold.} For $d\ge2$ there is a family of
exactly $2^{(T-1)(d-1)}$ streams, each with $T'\le1.12T+20$ steps of $m$
records, on which $\hat\tau=\tau$ on every stream and after every probe
deletion, such that every mechanism SRE for C1 with $\hat\tau$ has
$\max_D|\sigma(D)|\ge(T-1)(d-1)\ge T'd/45$, with the same average bound.
\end{theorem}

\paragraph{Proof idea.} We hide one secret bit for every coordinate of every
step after the first, in such a way that deleting one specific record reveals that
bit through whether a boundary appears. A mechanism that answers every deletion
correctly must then be able to recover every bit, so it must store them all.
Concretely, fix $a=\tfrac{5}{13}$, $e=\tfrac{12}{13}$ (so
$a^2+e^2=1$) and $\rho=a(m-1)/m<\tfrac12$. A secret $S=(s_1,\dots,s_{T-1})$,
$s_t\in\{\pm1\}^d$, sets the step means: $\mu_0=0$ and
$\mu_t=c_t+\tfrac{\rho\tau}{\sqrt d}s_t$, where $c_t$ is the mean of
$\mu_0,\dots,\mu_{t-1}$. Step $t$ holds $d$ \emph{probe} records
$x_{t,j}=c_t-(m-1)e\tau\,e_j$ and $m-d$ copies of a filler that brings the
step mean to $\mu_t$. Three facts finish the proof.
\emph{(i) A quiet prefix:} $\norm{\mu_t-c_t}=\rho\tau<\tau$, so every step
stays inside the threshold and no boundary appears before the step that is
probed. \emph{(ii) An exact decision identity:}
deleting $x_{t,j}$ moves step $t$'s mean to $\mu'_t$ with
\begin{equation}\label{eq:identity}
\norm{\mu'_t-c_t}^2=\tau^2\Big(1+\tfrac{2ae}{\sqrt d}\,s_{t,j}\Big),
\end{equation}
so a boundary appears at $t$ if and only if $s_{t,j}=+1$: the deletion moves
the mean close to the sphere of radius $\tau$ around $c_t$, and the secret bit
decides on which side of it the mean lands.
\emph{(iii) Probes that do not reveal the secret:} $x_{t,j}$ depends only on
$s_1,\dots,s_{t-1}$. For $S\ne S'$, let $t$ be the first step where they
differ and $j$ a differing coordinate; the request $(t,x_{t,j})$ is a record of
\emph{both} streams, and their post-deletion partitions differ at $t$. So
$\sigma$ must be injective on the family, which needs $(T-1)d$ bits; Kraft's
inequality gives the average bound. For (b), we append padding steps whose
means advance by exactly $\tau e_1$; the information steps' adjacent distances
stay below $2\rho\tau<\tau$, and a counting argument shows that the 90th
percentile lands among the padding distances, so $\hat\tau=\tau$ exactly,
before and after any probe deletion. The full proof is in
Appendix~\ref{app:thm2}.~$\square$

\paragraph{Why (iii) matters.} The argument is a counting argument: if two
secrets led to the same stored state, some request would get the same answer
for both, although retraining gives different answers. This only works if
that request can be posed without knowing the secret. If the request itself
encoded the secret, a mechanism storing nothing could read the answer off the
request, and the count would prove nothing. Fact~(iii) is
the property that rules this out; it is the same encoding strategy as in the
space lower bounds of \citet{ghazi2023ticketed} and
\citet{cherapanamjeri2025space}, whose results concern hypothesis classes
under 0--1 loss and do not cover partition-valued outputs.

\paragraph{Scope.} The family is a worst case: probe records have norm about
$(m-1)\tau$, fillers repeat, and (b) uses synthetic padding. The bound is a
statement about exact arithmetic; (b) relies on exact ties in the padding. It
covers the 90th percentile, not every data-derived threshold: the rule
$\hat\tau=2\max_k\norm{\mu_k-\bar\mu}$ never fires, since every centroid C1
compares against is an average of step means, so that rule needs no memory
at all. Bounded-error randomised mechanisms are not covered. Finally,
Theorem~\ref{thm:lower} counts bits and Theorem~\ref{thm:upper} counts real
numbers, and on the hard family each of \rc{}'s numbers needs about $\Theta(T)$
bits in exact arithmetic; so the two bounds do not match, and we claim no
optimality. What they show together is that no mechanism avoids a dependence
on $Td$, and that \rc{}'s state has that dependence in the number of stored
quantities. Beyond the proof, we checked the construction in exact and
100-digit arithmetic on every fooling pair at small shapes,
with an implementation of C1 written independently of ours
(Appendix~\ref{app:thm2-checks}).

\section{Experiments}\label{sec:experiments}

\paragraph{Streams.} We use four standard concept-drift benchmarks in arrival
order: Electricity \citep{harries1999elec}, Covertype
\citep{blackard1999covtype}, Weather \citep{elwell2011weather} and Rialto
\citep{losing2016rialto}, with standardised features
(Appendix~\ref{app:exp}). Each stream is cut into blocks of 500 rows, giving
$T=200$ (covtype), 164 (rialto), 90 (elec) and 36 (weather) steps. The last
100 rows of every block are a fixed evaluation slab; from the other 400 we
draw $n\in\{25,50,100,200,400\}$ rows per step, $\lfloor0.75n\rfloor$ for
training and the rest held out for C2's loss. The slab does not change with $n$, so the accuracy
readout has the same resolution across the sweep.

\paragraph{Protocol.} Units are ridge classifiers ($\lambda=1$); a prediction
averages the softmax outputs of the four most recent finalised units, and the
readout is accuracy averaged over steps. Every cell (dataset, policy, $n$,
seed) runs 150 single deletions of uniformly chosen training records, each
applied to the original stream. The ground truth is full retraining: the
partition re-derived and every unit refit from the raw retained data. We
compare it with \rc{} and with shard-only retraining, and report two quantities: the
\emph{violation rate}, the fraction of deletions on which shard-only
retraining keeps a partition retraining would not choose; and the
\emph{divergence}
$|\mathrm{acc}_{\text{shard only}}-\mathrm{acc}_{\text{retrain}}|$, how much
the accuracy of the model it returns differs from that of the retrained
model. With 12
seeds this is 480 cells and 72,000 deletions (the \emph{main grid}). The unit
of replication is the seed, and intervals are seed-bootstrap 95\% intervals.
For elec, weather and rialto the stream is too short for seeds to start at
different positions, so their intervals reflect row draws and deletions within
one stretch of stream (Appendix~\ref{app:window}). Some analyses were
specified after the main grid had been run; for the later runs (class-mean
exactness, clustering, window replication, second drift geometry) the failure
criteria were fixed before the run. Appendix~\ref{app:prereg} lists the
criteria that went against a claim.

\subsection{\rc{} is exact; shard-only retraining is not}

\begin{table}[t]
\caption{Exactness checks. ``Shard-only'' keeps the original partition and
refits units exactly; ``forgetful'' does not downdate at all. Both are
positive controls: a correct checker must catch them.}\label{tab:exact}
\centering\footnotesize
\setlength{\tabcolsep}{2pt}
\begin{tabular}{@{}lrl@{}}
\toprule
check (\rc{} unless noted) & deletions & result \\
\midrule
partition, main grid & 72,000 & all exact \\
partition, drift grid & 100,800 & all exact \\
ridge weights (Gram stat.) & 2,400 & err.\ $\le1.3{\times}10^{-10}$ \\
class-mean model & 3,600 & all exact$^{a}$ \\
\quad forgetful control & 3,600 & caught on 3,600 \\
\quad shard-only control & 3,600 & caught on 80$^{b}$ \\
shard-only, main grid & 72,000 & wrong on 1,531 \\
\bottomrule
\end{tabular}\\[2pt]
\parbox{\columnwidth}{\footnotesize $^{a}$Partitions, class counts and
predictions identical; class means within $1.7\times10^{-14}$ relative
error (float64). $^{b}$The 80 deletions that moved the partition; it passes
the other 3,520.}
\end{table}

Table~\ref{tab:exact} summarises the checks. \rc{} returned the retrained
partition on all 172,800 deletions in the main and planted-drift grids. With
class-mean units (C1 with the 90th-percentile threshold, 4 benchmarks,
$n\in\{25,100\}$, 3 seeds, the same streams),
it returned the retrained model on all 3,600 deletions. The two positive
controls show that the check can fail: a mechanism that never downdates is
caught everywhere, and shard-only retraining is caught on exactly the 80
deletions that moved the partition. On the main grid, shard-only retraining
kept the wrong partition on 1,531 of 72,000 deletions (2.1\%).

Table~\ref{tab:memory} reports memory. The class-sum state is 9 to 30 times
smaller than the raw data at $n=100$ and does not grow with $n$. Ridge units
under C1 need the per-step \emph{training} second moments, which are 1.6 to 11
times smaller than the raw data at $n=100$. C2 with ridge units also needs the
held-out second moments, and on covtype at $n=100$ this state is larger than
the raw data.

\begin{table}[t]
\caption{Stored floats (k${}=10^3$) at $n=100$: \rc{}'s state for C1 (step
sums and counts), for C1 with class-mean units (class sums), for C1 with ridge
units (step sums and training second moments, full matrices) and for C2 with
ridge units (training and held-out second moments); and the raw rows. Only
the raw column grows with $n$.}\label{tab:memory}
\centering\footnotesize
\setlength{\tabcolsep}{4pt}
\begin{tabular}{@{}lrrrrr@{}}
\toprule
data & C1 & C1 + class mean & C1 + ridge & C2 + ridge & raw data \\
\midrule
covtype & 11.0k & 88.0k & 670k & 1338k & 1080k \\
elec & 0.6k & 1.9k & 5.0k & 9.5k & 54.0k \\
rialto & 4.6k & 50.5k & 169k & 361k & 443k \\
weather & 0.3k & 1.0k & 3.2k & 6.1k & 28.8k \\
 
\bottomrule
\end{tabular}\\[2pt]
\parbox{\columnwidth}{\footnotesize Class sums include the held-out sum and
count C1 needs: $T(cd+c+d+1)$ floats. C1 with ridge: $T(d+1)+T(d^2+dc+1)$. C2
with ridge: $2T(d^2+dc+c^2+1)$.}
\end{table}

\subsection{How often shard-only retraining is wrong}

\begin{figure*}[t]
\centering
\includegraphics[width=\textwidth]{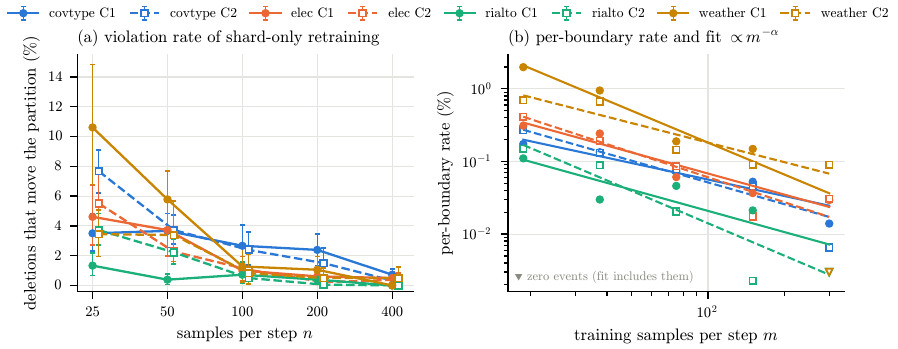}
\caption{(a) Fraction of deletions on which shard-only retraining keeps a
partition retraining would not choose, with seed-bootstrap 95\% intervals
(12 seeds, 1,800 deletions per point). (b) The same events per segment
boundary, with the binomial log-link fit $\propto m^{-\alpha}$ (lines); cells
with no events are plotted at the bottom and are included in the fit. Solid:
C1; dashed: C2.}
\label{fig:rates}
\end{figure*}

\begin{table}[t]
\caption{Violation rate (\%) at $n=25$ and $n=400$ with 95\% seed-bootstrap
intervals, and the per-boundary exponent $\alpha$ with its 95\% interval.
``$<0.17$'': no events in 1,800 deletions (one-sided 95\% Clopper--Pearson
bound). The rate is lower at $n=400$ in all 8 series (one-sided paired
Wilcoxon test over seeds, $p\le0.008$, all rejected after Holm
correction).}\label{tab:rates}
\centering\scriptsize
\setlength{\tabcolsep}{2.2pt}
\begin{tabular}{@{}llll@{}}
\toprule
series & $n=25$ & $n=400$ & $\alpha$ \\
\midrule
covtype C1 & 3.50 [2.33,4.78] & 0.72 [0.33,1.11] & 0.75 [0.58,0.94] \\
covtype C2 & 7.67 [6.22,9.11] & 0.22 [0.06,0.39] & 1.00 [0.81,1.22] \\
elec C1 & 4.61 [2.72,6.72] & 0.50 [0.17,0.89] & 0.97 [0.71,1.25] \\
elec C2 & 5.50 [3.61,7.56] & 0.39 [0.06,0.83] & 1.15 [0.81,1.58] \\
rialto C1 & 1.33 [0.67,2.17] & $<0.17$ & 0.97 [0.59,1.50] \\
rialto C2 & 3.72 [2.72,4.83] & $<0.17$ & 1.48 [1.22,1.86] \\
weather C1 & 10.61 [6.78,14.83] & $<0.17$ & 1.46 [1.17,1.80] \\
weather C2 & 3.44 [1.94,5.06] & 0.50 [0.00,1.22] & 0.90 [0.53,1.34] \\
 
\bottomrule
\end{tabular}
\end{table}

Figure~\ref{fig:rates} and Table~\ref{tab:rates} show the violation rate.
It reaches 10.6\% on weather with C1 and 7.7\% on covtype with C2 at $n=25$.
It is lower at $n=400$ than at $n=25$ in all eight dataset--policy series,
significantly after Holm correction; it is not monotone in $n$ in three of
them, so we claim only the endpoint comparison. Three series have no events
at $n=400$.

The number of segments changes with $n$ (up to $2.5\times$ on covtype), and
more segments give a deletion more chances to move one. To separate the effect
of more data per step from the effect of more boundaries, we fit the
\emph{per-boundary} rate: a binomial model with a log link,
$\log p=\log C-\alpha\log m+\log(\text{boundaries})$, where boundaries are
segments minus one and $m=0.75n$ is the nominal number of training samples per
step, with seed-bootstrap intervals. The exponent lies
between 0.75 and 1.48, and every interval excludes zero. An earlier,
independent run (block size 400, three datasets, 20 seeds, 27,000 deletions)
gives intervals that overlap these in all six shared series
(Appendix~\ref{app:alpha}). The raw-rate exponent broke our pre-registered
consistency criterion, so we do not quote it. The direction is known for
offline changepoint models: \citet{wilms2022graphical} report that with
larger samples ``almost no changepoint moves beyond its original location''.
What we add is the exponent for stream segmentation triggers and its
consequence for an exactness guarantee.

\subsection{What the error costs}

\begin{figure}[t]
\centering
\includegraphics[width=0.62\textwidth]{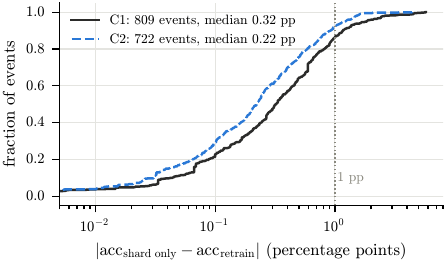}
\caption{Distribution of the accuracy divergence between shard-only
retraining and full retraining over all 1,531 deletions that moved the
partition (main grid, ridge units). Zero-divergence events lie off the
left edge.}
\label{fig:mag}
\end{figure}

When the partition moves, the model returned by shard-only retraining usually
differs from the retrained one by a fraction of an accuracy point
(Figure~\ref{fig:mag}). Event-level medians are 0.32 percentage points (pp)
for C1 (95\% interval [0.26, 0.43]) and 0.22~pp for C2 ([0.19, 0.26]); 86\%
and 92\% of events are below 1~pp. The tail is heavy: the 99th percentiles
are 4.5 and 1.6~pp and the maxima 5.8 and 4.4~pp. Per-dataset medians range
from 0.20 to 0.46~pp. Every cell's median is at least $1.8\times$ the
readout's resolution, and at least $6\times$ in 33 of 37 cells. These
magnitudes are for ridge units; the C1 rates above do not depend on the
learner, because C1 reads only step means. A fixed partition can cost little
utility on average, as \citet{chen2022grapheraser} report, and still change
the model by more than a point on about one partition-moving deletion in ten;
only the second is what an exactness claim is about.

\subsection{Do the triggers detect anything?}\label{sec:instruments}

\begin{figure}[t]
\centering
\includegraphics[width=0.72\textwidth]{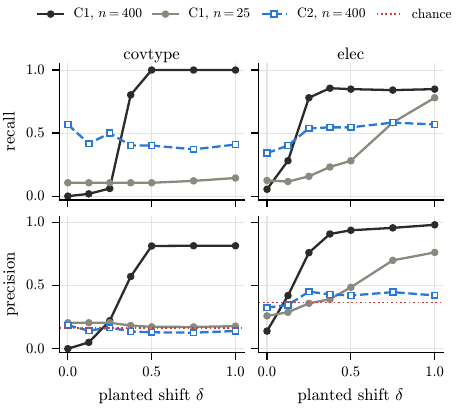}
\caption{Boundary alignment with 11 planted changepoints of size $\delta$
(12 seeds; a boundary counts if it lies within one step). Red dotted line:
precision of randomly placed boundaries.}
\label{fig:inst}
\end{figure}

Our violation rates are only informative about drift if the triggers place
boundaries where the data actually change; a trigger that fired at random would
also produce violations. We therefore shuffle covtype and elec to remove their natural drift,
plant 11 mean shifts of size $\delta$ in standardised units, and measure how
well boundaries align with them (Figure~\ref{fig:inst};
Appendix~\ref{app:planted}). C1 detects: at $\delta=1$ and $n\ge100$ its
recall is 1.00 on covtype and 0.85--0.86 on elec, with precision 0.82--0.98.
At $n=25$ on covtype it does not resolve the changes. C2 does not detect
reliably: its precision is at chance in 15 and below chance in 6 of 21 covtype
cells, and above chance in 10, at chance in 10 and below in 1 of 21 elec
cells, well below C1 once $\delta\ge0.5$ and $n\ge100$; its recall on covtype
does not rise with $\delta$. We therefore read C2's numbers as those
of a loss-based data-dependent policy, not as evidence about drift; the memory
results concern the statistic and are unaffected.

On the same planted grid (100,800 deletions), per-boundary violation rates are
below 1\% at every $\delta$. A pre-registered test for a rise-then-fall in
$\delta$, with the peak location predicted on one half of the seeds and tested
on the other, confirmed it in
0 of 5 testable series on an independent sparse-shift geometry (126,000
further deletions; Appendix~\ref{app:geom2}), so we make no claim about
drift strength.

\subsection{Clustering-based sharding}\label{sec:clustering}

\begin{table}[t]
\caption{Clustering-based sharding, 100 subjects, $K=10$: subject deletions
(of 100) that change the partition, with the Clopper--Pearson 95\% lower
bound, i.e.\ the lower end of the two-sided interval; the same for a matched
random-row placebo; median rows moved and
co-membership disagreement, subject/placebo (Mann--Whitney $p$).}\label{tab:s2}
\centering\scriptsize
\setlength{\tabcolsep}{1.8pt}
\begin{tabular}{@{}lllll@{}}
\toprule
PCA, clusterer & changed & plac. & rows moved & co-memb.\ (\%) \\
\midrule
refit, Lloyd & 100 (0.964) & 100 & 141/216 (0.75) & 1.41/2.13 \\
refit, $k$-means++ & 100 (0.964) & 100 & 176/158 (0.10) & 1.64/1.46 \\
refit, GMM & 100 (0.964) & 100 & 124/132 (0.52) & 1.85/1.98 \\
frozen, Lloyd & 99 (0.946) & 100 & 14/15 (0.60) & 0.14/0.15 \\
frozen, $k$-means++ & 100 (0.964) & 100 & 168/170 (0.98) & 1.57/1.58 \\
frozen, GMM & 100 (0.964) & 100 & 82/84 (0.33) & 1.25/1.32 \\
 
\bottomrule
\end{tabular}
\end{table}

MobText-SISA \citep{yonekura2025mobtext} shards a mobility corpus by
traversing Gaussian-mixture clusters round-robin, retrains only affected
shards, and states that the procedure achieves exact unlearning. We
re-implement the clustering step of its recipe on a surrogate corpus, since we
do not have its data, and test whether the cluster assignment, on which the
shard assignment depends, changes: 5,193 HuffPost articles \citep{misra2022news} embedded in 384
dimensions, 4,155 for training, PCA to 32 dimensions (refit on the retained
data, or fitted once and frozen) and $K=10$ clusters by Lloyd's algorithm
from fixed initial centroids, $k$-means++ or a diagonal GMM, all with fixed
seeds. Every pipeline reproduces its labels bit for bit on identical input.
We delete all articles of one byline subject (2--44 rows, median 4) for 100
subjects, with a placebo that deletes the same number of random rows.

The partition changed on at least 99 of 100 deletions in every pipeline
(Table~\ref{tab:s2}), so the problem is not specific to streams or to one
clustering algorithm. The \emph{size} of the change cannot be attributed to
the subject: random deletions of the same size change the clustering as often,
and we detect no difference in how much (Mann--Whitney $p\ge0.10$). The clustering is sensitive to small perturbations, and an exact
unlearner has to reproduce that sensitivity, because retraining does.

\section{Related work}

\paragraph{Exact unlearning by sharding.} SISA \citep{bourtoule2021sisa} and
its descendants partition and retrain. Over data-derived partitions,
\citet{chen2022grapheraser} recognise the problem and report approximate
unlearning, while other systems state exactness
\citep{yonekura2025mobtext,guo2026islenet,xu2025lmeraser}.
\citet{alshabanah2025metalearn} make the same observation for recommendation
and avoid the problem with random shards. In concurrent work,
\citet{tavory2026qss} unlearn from quantised sufficient statistics and, for
exact deletion of individual records, require the codebook to be independent
of the deletable data; \rc{} instead lets the partition depend on that data and
re-derives it.

\paragraph{Exactness under data-derived structure.}
\citet{brophy2021dare} recheck data-derived splits and retrain subtrees,
keeping the data; \citet{ginart2019making} quantise $k$-means and fall back to
retraining. Exact unlearning of a single ridge head from sufficient statistics
is given by \citet{huang2025acu} and \citet{quan2026exact}; they have one unit
and no partition. \citet{suriyakumar2022algorithms} show that data-dependent
hyperparameter choices break approximate unlearning guarantees;
\citet{yu2025impossibility} show path dependence across training stages.

\paragraph{Memory lower bounds.} \citet{ghazi2023ticketed} and
\citet{cherapanamjeri2025space} prove space lower bounds for exact
learning--unlearning schemes by encoding a secret in the dataset; their
results concern hypothesis classes under 0--1 loss. \citet{lu2025system}
relax exactness to what the system observes and leave non-monotone selection
open; \citet{gupta2021adaptive} study adaptively chosen deletion sequences.
Appendix~\ref{app:related} covers related work outside unlearning.

\section{Discussion}

\paragraph{Limitations.} Both theorems concern the novelty trigger. For the
loss-based trigger C2 we have an upper bound and no lower bound, and for Lloyd- or
EM-based clustering we know no small policy-sufficient statistic.
Theorem~\ref{thm:lower} is a worst-case bound over a constructed family, in
exact arithmetic, for single deletions and the 90th percentile. C1's global
threshold makes it an offline policy; a running-percentile variant is future
work. For three of four benchmarks the intervals are within one stretch of
stream. Class-mean units are a weaker learner than ridge, and our divergence
magnitudes are measured with ridge. The clustering study uses a surrogate
corpus, not the original system's data. Finally, \rc{} is exact, not private:
when a step holds a single record of a class, the stored class sum \emph{is}
that record, so the statistics need the same protection as the data.

\paragraph{What practitioners should take away.} If a system derives its
partition from the data and claims exact unlearning, the claim holds only for a
partition that retraining might not choose. For trigger-based segmentation the
condition is cheap to discharge: \rc{} needs $O(Tcd)$ numbers for a
class-mean model and keeps no training data. Without such a statistic, the honest
choice is that of \citet{chen2022grapheraser}: call the method approximate and
say how approximate.

\section{Conclusion}

Exactness of sharded unlearning silently assumes that
the partition does not depend on the data. We named the missing requirement,
gave a mechanism that meets it from $O(Td)$ stored numbers, proved that every
mechanism needs $\Omega(Td)$ bits in the worst case, and measured how often and
how badly the assumption fails in practice. One of our
own instruments, the loss-based trigger C2, turned out not to be a reliable
drift detector (\S\ref{sec:instruments}).

\section*{AI use statement}
The research questions and the main ideas of this paper are the authors' own.
They grew out of the authors' earlier work on streaming unlearning and their
analysis of why it failed: the observation that data-derived partitions break
exact unlearning, the formulation of structural retrain-equivalence, the idea
behind \rc{} of tracking deletions through stored summary statistics from which
the partition can be recomputed, the choice of the theorems to establish, the
design of the experiments, and the interpretation of their results, including
the decisions to drop or narrow claims the evidence did not support.

We used a generative AI assistant (Claude) as a tool under the authors'
direction, for the following tasks, which we disclose here. \emph{Implementation and experiments:} the assistant implemented the
code to the authors' specifications, ran the experiments the authors designed,
and carried out the statistical analyses. \emph{Proofs:} the assistant helped
develop and write out the proofs of Theorems~\ref{thm:upper}
and~\ref{thm:lower}, including the construction used in
Theorem~\ref{thm:lower}, and wrote the exact-arithmetic checks of
Appendix~\ref{app:thm2-checks}. \emph{Writing:} the assistant helped write and
edit the paper, produce its figures and tables, search and check the
literature, and suggest the method's name; it also labelled the subjects in
Appendix~\ref{app:clusterdetails}.
The authors directed and reviewed all AI-assisted work. For the
experiments, this included controls designed to fail, a full replay
of the experiments, and independent audits of the code and of the
numbers reported in the paper. For the proofs, the authors read the
proofs of Theorems~\ref{thm:upper} and~\ref{thm:lower} and checked the
construction of Theorem~\ref{thm:lower} by hand on a worked example.
The proofs were also stress-tested by AI-based adversarial review, and
the construction was checked in exact arithmetic on every fooling pair
at small shapes (Appendix~\ref{app:thm2-checks}). We take responsibility
for the final content of this work, including text, claims, or
artifacts produced with the aid of generative AI.

\clearpage
\appendix
\raggedbottom
\makeatletter\setlength{\@fptop}{0pt}\makeatother

\section{Definitions}\label{app:defs}

\paragraph{The novelty trigger C1.} The policy below is a literal
transcription of our implementation, and it is the object Theorems~\ref{thm:upper}
and~\ref{thm:lower} are about. Both tests use a strict inequality.

\begin{algorithm}[H]
\caption{C1 with threshold $\theta$ on step means $\mu_0,\dots,\mu_{T-1}$}\label{alg:c1}
\begin{algorithmic}[1]
\State $s\gets0$;\ $L\gets[\,]$ (finalised centroids);\ $\Pp\gets[\,]$
\For{$t=0,1,\dots,T-1$}
\State $\textit{novel}\gets\textsf{false}$
\If{$t>s$ \textbf{and} $\norm{\mu_t-\mathrm{mean}(\mu_s,\dots,\mu_{t-1})}>\theta$} $\textit{novel}\gets\textsf{true}$ \EndIf
\If{\textbf{not} \textit{novel} \textbf{and} $L\ne[\,]$ \textbf{and} $\min_{c\in L}\norm{\mu_t-c}>\theta$} $\textit{novel}\gets\textsf{true}$ \EndIf
\If{\textit{novel} \textbf{and} $t>s$}
\State append segment $(s,t-1)$ to $\Pp$;\ append $\mathrm{mean}(\mu_s,\dots,\mu_{t-1})$ to $L$;\ $s\gets t$
\EndIf
\EndFor
\State append $(s,T-1)$ to $\Pp$;\ \Return $\Pp$
\end{algorithmic}
\end{algorithm}

\paragraph{The percentile threshold.} Let $g_k=\norm{\mu_{k+1}-\mu_k}$ for
$0\le k\le T-2$, a \emph{list} of $N=T-1$ values with repetitions, sorted as
$a_0\le\dots\le a_{N-1}$. With $h=\tfrac{9}{10}(N-1)$ and $k=\lfloor h\rfloor$,
$\hat\tau=a_k+(h-k)(a_{k+1}-a_k)$, and $\hat\tau=a_k$ when $h=k$. This is the
default (linear) percentile of NumPy at 90. Reading the distances as a set
instead of a list would change the threshold, and Lemma~\ref{lem:pin} would
fail.

\paragraph{The loss-based trigger C2.} For the open segment, a ridge unit
($\lambda=1$) is fitted on the segment's cumulative training Gram matrices. At
each new step its squared loss on that step's held-out rows is computed from
the step's held-out second moments, without stored samples. The trigger
compares the mean loss of every split of the open segment's loss history into
an older and a more recent window (each of length at least 2) and fires when
the difference exceeds $\varepsilon=\sqrt{\log(4/\delta_A)/(2m_h)}\,\hat s$,
where $1/m_h=1/n_{\rm old}+1/n_{\rm rec}$ for window lengths $n_{\rm old},n_{\rm rec}$, $\hat s$ the standard
deviation of the loss history and $\delta_A=0.05$.

\subsection{The deletion of Figure~\ref{fig:overview}, computed}\label{app:toy}
\begin{figure}[h]
\centering
\includegraphics[width=0.62\textwidth]{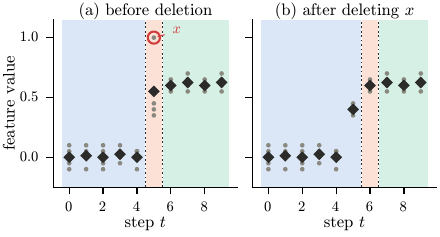}
\caption{Why shard-only retraining is not exact. A one-dimensional stream with
four records per step (grey dots; diamonds are step means), segmented by C1
with $\tau=0.5$ (shading). (a)~Step~5's mean is far from the open segment's
centroid, so it starts a segment. (b)~After deleting the record $x$, step~5 no
longer fires; re-deriving gives segments $\{0..5\},\{6\},\{7..9\}$ instead of
$\{0..4\},\{5\},\{6..9\}$. Shard-only retraining keeps (a)'s boundaries and
refits step~5's unit on three records, a model that retraining never produces.
Both partitions were computed with our implementation of C1.}
\label{fig:toy}
\end{figure}

Figure~\ref{fig:toy} runs our implementation of C1 on the one-dimensional stream sketched in Figure~\ref{fig:overview}, before and after the deletion.

\section{Proof of Theorem~\ref{thm:upper}}\label{app:thm1}

\emph{(a)} C1 reads the stream only through the step means
(Algorithm~\ref{alg:c1}), and $\hat\tau$ is a function of the step means. The
step mean is $\mu_t=\Sigma_t/n_t$ with $\Sigma_t=\sum_{(x,y)\in D_t}x$ and
$n_t=|D_t|$, so $\Pp(D)$ is a function of $\{(\Sigma_t,n_t)\}_{t<T}$, which
is the policy-sufficiency claim. Deleting $(x,y)$ from step $t$ gives
$(\Sigma_t-x,\ n_t-1)$ and leaves every other step unchanged, which is exact
downdate. \rc{} applied to the downdated statistic therefore runs C1 on the
step means of $D\setminus r$, with the threshold re-derived from them, and
returns $\Pp(D\setminus r)$. The state has $T(d+1)$ numbers whatever the
sizes $|D_t|$.

\emph{(b)} Let $\Sigma_{t,k}=\sum_{(x,y)\in D_t,\,y=k}x$ and
$n_{t,k}=|\{(x,y)\in D_t:y=k\}|$. Then $\Sigma_t=\sum_k\Sigma_{t,k}$ and
$n_t=\sum_k n_{t,k}$, so by (a) the class statistic determines the partition.
For a segment $s$, the class means of its unit are
$\big(\sum_{u\in s}\Sigma_{u,k}\big)/\big(\sum_{u\in s}n_{u,k}\big)$ over the
classes with a positive count, so every unit, and hence the whole model, is a
function of the class statistic and the partition. Deleting $(x,y)$ subtracts
$x$ from $\Sigma_{t,y}$ and $1$ from $n_{t,y}$. Retraining on $D\setminus r$
computes exactly these quantities, so \rc{} returns $\Aa(D\setminus r)$. The
state has $Tc(d+1)$ numbers and contains no record. \hfill$\square$

\emph{Remark.} In our experiments the step mean pools training and held-out
rows, and deletions remove training rows; the implementation therefore also
stores each step's held-out sum and count, $T(cd+c+d+1)$ floats in total
(Table~\ref{tab:memory}). Ridge units are not covered by (a): two streams can
share every $(\Sigma_t,n_t)$, hence the partition, and still have different
ridge weights.

\section{Proof of Theorem~\ref{thm:lower}}\label{app:thm2}

\paragraph{Roadmap.} The proof has three parts. Lemma~\ref{lem:c1} records
three simple facts about how C1 decides where boundaries go.
Lemma~\ref{lem:fool} is the counting argument: if, for every pair of secrets,
some deletion is valid in both streams but gives different partitions, then
the stored state must tell all secrets apart and so needs one bit per secret
bit. The rest builds streams with this property (Lemma~\ref{lem:constr}), first
for a fixed threshold and then, by adding padding steps that pin the threshold,
for the 90th percentile (Lemmas~\ref{lem:adj} and~\ref{lem:pin}).

Throughout, arithmetic is exact, a stream $D=(D_0,\dots,D_{n-1})$ has
non-empty multisets $D_t\subset\R^d$ (labels play no role for C1 and can be
fixed), and a request $(t,x)$ with $x\in D_t$ deletes one occurrence of $x$.
If $|D_t|=m$, the new mean of step $t$ is
\begin{equation}\label{eq:downdate}
\mu'_t=\frac{m\mu_t-x}{m-1},
\end{equation}
and all other steps are unchanged. We write $C1_\theta$ for
Algorithm~\ref{alg:c1}, $P^{\rm fix}_\tau(D)=C1_\tau(\mu(D))$ and
$P^{\rm pct}(D)=C1_{\hat\tau(D)}(\mu(D))$.

\subsection{Two general lemmas}

\begin{lemma}[Behaviour of C1]\label{lem:c1}
Fix $\theta$ and means $\mu_0,\dots,\mu_{n-1}$; call step $t\ge1$ novel if
\textit{novel} is true at iteration $t$, and write
$c_t=\frac1t\sum_{k<t}\mu_k$.
(A1) The boundaries (first elements of segments) of the output are exactly
$\{0\}\cup\{t\ge1:t\text{ novel}\}$.
(A2) Whether $t$ is novel depends only on $\theta$ and $\mu_0,\dots,\mu_t$.
(A3) If $\norm{\mu_k-c_k}\le\theta$ for every $1\le k\le t-1$, no step in
$1,\dots,t-1$ is novel, and $t$ is novel if and only if
$\norm{\mu_t-c_t}>\theta$.
\end{lemma}

\begin{proof}
(A1) The variable $s$ only takes the value $0$ or the index of an earlier
iteration, so at every $t\ge1$ the guard $t>s$ holds; at $t=0$ it fails and
$L$ is empty, so step $0$ is never novel. A novel step appends $(s,t-1)$ and
sets $s=t$; the segment starting at $t$ is appended later. So the first
elements of the output are $0$ followed by the novel steps.
(A2) The loop state $(s,L)$ at the start of iteration $t$ is computed from
$\mu_0,\dots,\mu_{t-1}$ and $\theta$, and the decision at $t$ uses only that
state, $\mu_t$ and $\theta$.
(A3) By induction on $k=1,\dots,t$: if no step before $k$ is novel, then
$s=0$ and $L$ is empty at iteration $k$, so the open centroid is $c_k$ and the
second test cannot fire; hence $k$ is novel iff $\norm{\mu_k-c_k}>\theta$.
For $k\le t-1$ this is false by hypothesis, and at $k=t$ it is the claim.
\end{proof}

\begin{lemma}[A fooling set bounds the state]\label{lem:fool}
Let $\{D_S:S\in\{\pm1\}^N\}$ be streams such that for all $S\ne S'$ some
request $r$ is valid for both $D_S$ and $D_{S'}$ and
$P(D_S\setminus r)\ne P(D_{S'}\setminus r)$. Then the streams are pairwise
distinct, and every mechanism $(\sigma,A)$ that is SRE for $P$ on the family
satisfies: (i) $S\mapsto\sigma(D_S)$ is injective; (ii)
$\max_S|\sigma(D_S)|\ge N$; (iii) if $\{\sigma(D_S)\}$ is prefix-free, then
$2^{-N}\sum_S|\sigma(D_S)|\ge N$.
\end{lemma}

\begin{proof}
(i) If $\sigma(D_S)=\sigma(D_{S'})$, then $A(\sigma(D_S),r)=A(\sigma(D_{S'}),r)$,
but SRE makes the two sides $P(D_S\setminus r)\ne P(D_{S'}\setminus r)$. The
same argument shows $D_S\ne D_{S'}$. (ii) There are $2^N-1$ bit strings
shorter than $N$. (iii) The lengths $\ell_S$ of a prefix-free code satisfy
Kraft's inequality $\sum_S2^{-\ell_S}\le1$; by convexity of $x\mapsto2^{-x}$,
$2^{-\mathbb E\ell}\le\mathbb E\,2^{-\ell}\le2^{-N}$, so $\mathbb E\ell\ge N$.
\end{proof}

Lemma~\ref{lem:fool} is the standard fooling-set argument of one-way
communication \citep{kushilevitz1997communication}. It does not need the
distinguishing request to be the same for all secrets, only that, for each
pair, one request is valid in \emph{both} streams.

\subsection{The construction}

Each step $t\ge1$ hides $d$ secret signs. Its mean sits at distance
$\rho\tau<\tau$ from the running centroid, in a direction set by the signs,
so the undeleted stream never triggers. Each step also contains $d$ probe
records, one per coordinate, placed so that deleting the probe for coordinate
$j$ moves the mean onto the sphere of radius $\tau$ around the centroid, nudged
outwards or inwards according to the $j$-th sign. The probes depend only on
earlier steps, so they are the same records in any two streams that agree up to
step $t-1$.

Fix $d\ge1$, $T\ge2$, $\tau>0$, a non-empty index set $J\subseteq\{1,\dots,d\}$
and an integer $m\ge|J|+1$. Put $a=5/13$ and $e=12/13$ (so $a^2+e^2=1$), and
$\rho=a(m-1)/m$, so that $0<\rho<a<\tfrac12$ and $\frac{m}{m-1}\rho=a$.

\emph{Secret.} $S=(s_1,\dots,s_{T-1})$ with $s_t\in\{\pm1\}^d$ and
$s_{t,i}=+1$ fixed for $i\notin J$: $N=(T-1)|J|$ free bits.

\emph{Means.} $\mu_0=0$; for $t\ge1$, $c_t=\frac1t\sum_{k<t}\mu_k$,
$w_t=\frac{\rho\tau}{\sqrt d}s_t$ and $\mu_t=c_t+w_t$, so $\norm{w_t}=\rho\tau$.

\emph{Records.} $D_0$ is $m$ copies of $0$. For $1\le t\le T-1$, $D_t$ consists
of the probes $x_{t,j}=c_t-(m-1)e\tau\,e_j$ for $j\in J$, and $m-|J|\ge1$
copies of
\[
y_t=c_t+\frac{m\,w_t+(m-1)e\tau\sum_{j\in J}e_j}{m-|J|}.
\]

\begin{lemma}\label{lem:constr}
For every $S$ and $1\le t\le T-1$: (C1) $|D_t|=m$ and $D_t$ has mean $\mu_t$;
(C2) $\norm{\mu_t-c_t}=\rho\tau<\tau$; (C3) $\mu_k$ depends only on
$s_1,\dots,s_k$, so $c_t$, the probes $x_{t,j}$ and $D_0,\dots,D_{t-1}$ depend
only on $s_1,\dots,s_{t-1}$; (C4) for $j\in J$, deleting $(t,x_{t,j})$ gives
\[
\norm{\mu'_t-c_t}^2=\tau^2\Big(1+\frac{2ae}{\sqrt d}\,s_{t,j}\Big),
\]
so $\norm{\mu'_t-c_t}>\tau$ if and only if $s_{t,j}=+1$.
\end{lemma}

\begin{proof}
(C1) The records sum to
$|J|c_t-(m-1)e\tau\sum_Je_j+(m-|J|)c_t+mw_t+(m-1)e\tau\sum_Je_j=m\mu_t$.
(C2) $\mu_t-c_t=w_t$. (C3) By induction, since $\mu_k$ is built from $c_k$
and $s_k$. (C4) By~\eqref{eq:downdate} and (C1),
$\mu'_t=\frac{mc_t+mw_t-c_t+(m-1)e\tau e_j}{m-1}=c_t+\frac{m}{m-1}w_t+e\tau e_j$.
With $\beta=\frac{m}{m-1}\cdot\frac{\rho\tau}{\sqrt d}=\frac{a\tau}{\sqrt d}$,
the vector $\mu'_t-c_t$ has coordinates $\beta s_{t,i}$ for $i\ne j$ and
$\beta s_{t,j}+e\tau$ at $j$, so its squared norm is
$d\beta^2+e^2\tau^2+2\beta e\tau s_{t,j}=\tau^2(a^2+e^2)+\frac{2ae\tau^2}{\sqrt d}s_{t,j}$.
\end{proof}

\subsection{Part (a): fixed threshold}

Take $J=\{1,\dots,d\}$ and $m\ge d+2$. For $S\ne S'$, let $t$ be the least
step with $s_t\ne s'_t$, pick $j$ with $s_{t,j}\ne s'_{t,j}$ and let
$r=(t,x_{t,j})$. By (C3), $x_{t,j}$ is the same vector in both streams and lies
in both copies of $D_t$, so $r$ is valid for both. In $D_S\setminus r$, steps
$0,\dots,t-1$ are unchanged and satisfy $\norm{\mu_k-c_k}=\rho\tau\le\tau$ by
(C2), so by (A3) step $t$ is novel iff $\norm{\mu'_t-c_t}>\tau$, i.e.\ iff
$s_{t,j}=+1$ by (C4); likewise for $S'$. By (A1), exactly one of
$P^{\rm fix}_\tau(D_S\setminus r)$ and $P^{\rm fix}_\tau(D_{S'}\setminus r)$
has a boundary at $t$. Lemma~\ref{lem:fool} with $N=(T-1)d$ gives
Theorem~\ref{thm:lower}(a). \hfill$\square$

\subsection{Part (b): the 90th-percentile threshold}

Let $d\ge2$ and $J=\{1,\dots,d-1\}$, so $N=(T-1)(d-1)$. The stream consists of
the information steps $0,\dots,T-1$ above, followed by
$P=\max(\lceil(T+18)/9\rceil,\,22-T)$ padding steps: for $i=1,\dots,P$, step
$T-1+i$ is $m$ copies of $\mu_{T-1}+i\tau e_1$. Its length is $T'=T+P$. The
probe requests are $(t,x_{t,j})$ for $1\le t\le T-1$ and $j\in J$. Padding
steps may themselves become boundaries in the undeleted stream; this is
harmless, because by (A2) the decisions at steps $t\le T-1$ depend only on
steps up to $t$ and on the threshold.

\begin{lemma}[Adjacent distances]\label{lem:adj}
With $g_k=\norm{\mu_{k+1}-\mu_k}$: (D1) $g_k<\tau$ for $0\le k\le T-2$;
(D2) $g_k=\tau$ for the $P$ indices $T-1\le k\le T'-2$.
\end{lemma}

\begin{proof}
(D1) $g_0=\norm{w_1}=\rho\tau$ since $c_1=\mu_0=0$. For $k\ge1$,
$c_{k+1}=c_k+\frac{w_k}{k+1}$, so $\mu_{k+1}-\mu_k=w_{k+1}-\frac{k}{k+1}w_k$,
whose norm is at most $\rho\tau(1+\frac{k}{k+1})<2\rho\tau<\tau$.
(D2) Consecutive padding means, and $\mu_{T-1}$ to $\mu_T$, differ by exactly
$\tau e_1$.
\end{proof}

The intuition for the next lemma: every padding step moves the mean by exactly
$\tau$, while every information step moves it by less, so at least nine in ten
of the adjacent distances can be made equal to $\tau$. A probe deletion
changes at most two distances, which is not enough to move the 90th percentile
off $\tau$.

\begin{lemma}[The threshold is pinned]\label{lem:pin}
$\hat\tau(D_S)=\tau$, and $\hat\tau(D_S\setminus(t,x_{t,j}))=\tau$ for every
probe.
\end{lemma}

\begin{proof}
There are $N_g=T'-1$ distances. A probe deletion at $t\in[1,T-1]$ changes only
$\mu_t$, hence only $g_{t-1}$ and $g_t$. By Lemma~\ref{lem:adj}, at most
$T$ distances are then below $\tau$, at most $2$ above, and the rest equal
$\tau$; the undeleted stream has $T-1$ below and none above. In the sorted list
every position $i$ with $\#\{<\tau\}\le i\le N_g-1-\#\{>\tau\}$ holds $\tau$.
With $h=0.9(N_g-1)$: $\lfloor h\rfloor\ge T$, because
$T\le0.9(T+P-2)\iff9P\ge T+18$; and $\lceil h\rceil\le N_g-3$, because
$0.9(N_g-1)\le N_g-3\iff N_g\ge21\iff T+P\ge22$. Both hold by the choice of
$P$, so $a_{\lfloor h\rfloor}=a_{\lceil h\rceil}=\tau$ and $\hat\tau=\tau$.
\end{proof}

\emph{Proof of (b).} For $S\ne S'$ choose $r=(t,x_{t,j})$ as in (a); it is valid
for both streams by (C3). By Lemma~\ref{lem:pin}, $P^{\rm pct}$ uses
$\theta=\tau$ on both $D_S\setminus r$ and $D_{S'}\setminus r$; then (A3),
(C4) and (A1) give exactly one boundary at $t$ between the two, and
Lemma~\ref{lem:fool} gives the bound with $N=(T-1)(d-1)$. For the sizes: if
$2\le T\le18$ then $P=22-T$ and $T'=22\le1.12T+20$; if $T\ge19$ then
$P=\lceil(T+18)/9\rceil\le(T+26)/9$ and $T'\le(10T+26)/9\le1.12T+20$. Finally,
$(T-1)(d-1)\ge\frac{T}{2}\cdot\frac{d}{2}=\frac{Td}{4}\ge\frac{(1.12T+20)d}{45}$
for $T\ge2$. \hfill$\square$

\subsection{Remarks on the scope}\label{app:thm2-remarks}

\begin{enumerate}\itemsep1pt
\item \emph{Samples per step.} The proof uses only $m\ge|J|+1$; the
statement's $m\ge d+2$ covers both parts.
\item \emph{Record norms.} Probes have norm about $(m-1)\frac{12}{13}\tau$ and
fillers can be larger, so the family violates any bound on the data norm that
is small relative to $m\tau$. A bounded-norm variant is open.
\item \emph{Exact arithmetic.} Lemma~\ref{lem:pin} uses exact ties. In float64,
$\hat\tau$ is within about $10^{-15}\tau$ of $\tau$ while the decision margin
at $t$ is $\frac{120}{169}\tau^2/\sqrt d$. In every float instance we checked,
the decision at the probed step agreed with exact arithmetic; the full
post-deletion partition after step $t$ differed in 4 of 190 cases at $T=20$,
because the padding contains exact ties. The theorem is a statement about exact
arithmetic.
\item \emph{Which percentile.} The proof covers the 90th percentile. The same
padding idea should work for any fixed interior percentile with $P$ rescaled;
we do not prove it. The claim is false for data-derived thresholds in general:
with $\hat\tau=2\max_k\norm{\mu_k-\bar\mu}$, every centroid C1 compares
against is an average of step means, so its distance to any $\mu_t$ is at most
$\max_k\norm{\mu_t-\mu_k}\le\hat\tau$; the strict test never fires, and the
partition needs no memory.
\item \emph{Bits and real numbers.} A single real number can encode any finite
secret, so no statement about the number of stored quantities follows from
Theorem~\ref{thm:lower}, and we make none. On the hard family,
Theorem~\ref{thm:upper}'s statistic needs about $\Theta(T)$ bits per number in
exact rational arithmetic, since the denominators of $c_t$ grow like
$\mathrm{lcm}(1,\dots,t)$.
\item \emph{Strengthenings not claimed.} Nothing in Lemmas~\ref{lem:adj}
and~\ref{lem:pin} uses the fixed coordinate, so (b) should hold with
$J=\{1,\dots,d\}$. The pairing has the structure of augmented INDEX, so a
bounded-error randomised version with about $(1-H(\varepsilon))N$ bits should
follow. Neither is proved here.
\end{enumerate}

\subsection{A worked example}

Part (a) with $d=1$, $T=3$, $m=3$, $\tau=1$ gives $\rho=10/39$ and probe
offset $(m-1)e\tau=24/13$. For $s_1=+1$: $\mu_1=10/39$, the step-1 probe is
$-24/13$ with two fillers $17/13$; then $c_2=5/39$ and the step-2 probe is
$-67/39$. For $s_1=-1$ the step-2 probe is $-77/39$, so it depends on $s_1$
only. Deleting a probe gives $\norm{\mu'_t-c_t}=17/13>1$ when $s_{t,1}=+1$
and $7/13<1$ when $s_{t,1}=-1$; indeed $(17/13)^2=1+120/169$ and
$(7/13)^2=1-120/169$, as in (C4). The undeleted partition is one segment for
all four secrets; the step-1 probe splits $s_1$, and for $s_1=+1$ the request
$(2,-67/39)$ is a record of both remaining streams and splits $s_2$. Any exact
mechanism therefore needs four states, i.e.\ $(T-1)d=2$ bits.

\subsection{Machine checks}\label{app:thm2-checks}

The proof above is complete on its own. As a further check we ran the
construction in 100-digit arithmetic with an implementation of C1 written
independently of ours, over every secret, every probe and every fooling pair
at small shapes in both regimes (236 probes and 350 pairs, no failures), and
compared the decisions with our float64 implementation (354 probes, no
mismatches). A second, independent exact implementation over
$\mathbb Q(\sqrt d)$ checked 470,190 pairs per regime, every branch boundary
of $P$, and the size claims up to $T=10^5$, with no failures. Positive
controls, broken constructions with $e$ halved or the padding truncated, are
caught (32 of 64 and 56 of 64 checks fail).

\section{Experimental details}\label{app:exp}

\begin{table}[H]
\caption{Benchmarks. Features are standardised with full-stream statistics
(this affects neither the partition replay nor SRE). Blocks of 500 rows, at
most 200 steps.}\label{tab:data}
\centering\small
\begin{tabular}{@{}lrrrrl@{}}
\toprule
dataset & rows & $d$ & $c$ & $T$ & source \\
\midrule
covtype & 581,012 & 54 & 7 & 200 & \citet{blackard1999covtype} \\
elec & 45,312 & 6 & 2 & 90 & \citet{harries1999elec} \\
rialto & 82,250 & 27 & 10 & 164 & \citet{losing2016rialto} \\
weather & 18,159 & 8 & 2 & 36 & \citet{elwell2011weather} \\
\bottomrule
\end{tabular}
\end{table}

\paragraph{Streams.} Rows stay in arrival order. Each block of 500 rows has a
fixed 100-row evaluation slab at its end; the $n$ rows of a step are drawn
without replacement from the remaining 400, and 75\% of them are training rows.
The step mean pools all $n$ drawn rows. On covtype the seed also selects a
200-block window; the other three benchmarks have exactly one window at this
block size, so seeds there differ only in row draws (at $n=400$, only in the
train/held-out split) and deletions.

\paragraph{Deletions and ground truth.} A cell draws 150 (step, training row)
pairs uniformly and answers each as a single deletion from the original
stream. For each, the ground truth rebuilds the step's statistics from the
retained raw rows, re-derives the partition and refits the units; \rc{}
downdates the stored statistics and re-runs the policy. A partition check is
made on every deletion; ridge weights are compared on 5 deletions per cell
(those that moved the partition first). Divergence is computed on every
deletion that moved the partition and on up to 8 that did not (a zero-check:
3,832 such deletions, all exactly 0).

\paragraph{Learner and readout.} Ridge units with $\lambda=1$ on one-hot
targets. At step $t$ the ensemble averages the softmax outputs of the at most
4 most recent units finalised strictly before $t$; the readout is the mean,
over steps, of its accuracy on the step's evaluation slab. The resolution of
this readout is $1/(100\cdot\#\text{scored steps})$.

\paragraph{Statistics.} Intervals on rates are seed-bootstrap percentiles
(2,000 resamples). Event-level magnitude intervals resample seeds within each
cell (5,000 resamples). The $n=25$ versus $n=400$ comparison is a one-sided
Wilcoxon signed-rank test paired by seed, Holm-corrected over 8 series. The
exponent is a maximum-likelihood binomial fit with a log link and an offset of
$\log(\text{mean segments}-1)$, with seed-bootstrap intervals; $m$ is the
nominal $0.75n$, while the actual number of training rows is
$\lfloor0.75n\rfloor$.

\paragraph{Class-mean experiment.} C1 with the 90th-percentile threshold; 4 benchmarks, $n\in\{25,100\}$, seeds
0--2, 150 deletions each, on the main grid's streams. The checks, fixed before
the run: partition identical, class counts identical, class means within
$10^{-10}$ relative error and predictions identical on a fixed 500-row probe
on every deletion; at least 20 deletions must move the partition (80 did:
weather 53, elec 16, covtype 10, rialto 1); the forgetful control must be
caught everywhere; the shard-only control must be caught on exactly the
deletions that moved the partition; a ridge arm handed only $\{\Sigma_t,n_t\}$
must not return a model. All passed.

\paragraph{Compute.} CPU only: a 2-core cloud container (about 7\,GB RAM) and
a 2-core workstation. The replays of the main grid, the planted-drift grid and
the second exponent run used Python with NumPy 2.4, SciPy 1.17 and
scikit-learn 1.8, and reproduced the original reports value for value once the
original bootstrap setting (2,000 resamples) was used; the class-mean run used
Python 3.10 with NumPy 2.2, SciPy 1.15 and scikit-learn 1.7.

\section{Additional results}

\subsection{All cells of the main grid}

Table~\ref{tab:allcells} lists every cell of the main grid.

\begin{table}[p]
\caption{Main grid, all 40 cells (12 seeds, 150 deletions each). Rate with
95\% seed-bootstrap interval; mean number of segments; per-boundary rate;
median divergence in pp ($^\dagger$: rests on 4 or fewer seeds with events);
median divided by the readout resolution.}\label{tab:allcells}
\centering\scriptsize
\begin{tabular}{@{}lllrlrrll@{}}
\toprule
data & pol. & $n$ & events & rate (\%) & segments & per-bdry (\%) & median (pp) & /resol. \\
\midrule
covtype & C1 & 25 & 63/1800 & 3.50 [2.33,4.78] & 21.1 & 0.174 & 0.453 & 71.3 \\
covtype & C1 & 50 & 66/1800 & 3.67 [2.56,4.83] & 28.3 & 0.134 & 0.258 & 43.4 \\
covtype & C1 & 100 & 48/1800 & 2.67 [1.50,4.06] & 37.3 & 0.073 & 0.180 & 32.2 \\
covtype & C1 & 200 & 43/1800 & 2.39 [1.33,3.45] & 46.4 & 0.053 & 0.115 & 21.0 \\
covtype & C1 & 400 & 13/1800 & 0.72 [0.33,1.11] & 52.8 & 0.014 & 0.116 & 21.5 \\
\midrule
covtype & C2 & 25 & 138/1800 & 7.67 [6.22,9.11] & 29.4 & 0.270 & 0.190 & 36.4 \\
covtype & C2 & 50 & 67/1800 & 3.72 [2.78,4.72] & 29.4 & 0.131 & 0.258 & 50.1 \\
covtype & C2 & 100 & 43/1800 & 2.39 [1.39,3.61] & 32.2 & 0.076 & 0.185 & 35.8 \\
covtype & C2 & 200 & 27/1800 & 1.50 [0.72,2.50] & 33.9 & 0.046 & 0.249 & 48.2 \\
covtype & C2 & 400 & 4/1800 & 0.22 [0.06,0.39] & 34.9 & 0.007 & 0.147$^\dagger$ & 28.6 \\
\midrule
elec & C1 & 25 & 83/1800 & 4.61 [2.72,6.72] & 15.8 & 0.311 & 0.488 & 26.0 \\
elec & C1 & 50 & 67/1800 & 3.72 [2.00,5.89] & 16.3 & 0.243 & 0.321 & 18.9 \\
elec & C1 & 100 & 18/1800 & 1.00 [0.33,1.94] & 17.4 & 0.061 & 0.309 & 18.5 \\
elec & C1 & 200 & 11/1800 & 0.61 [0.22,1.06] & 17.7 & 0.037 & 0.304 & 19.2 \\
elec & C1 & 400 & 9/1800 & 0.50 [0.17,0.89] & 18.0 & 0.029 & 0.401 & 27.2 \\
\midrule
elec & C2 & 25 & 99/1800 & 5.50 [3.61,7.56] & 14.3 & 0.412 & 0.139 & 11.6 \\
elec & C2 & 50 & 41/1800 & 2.28 [1.44,3.17] & 12.8 & 0.192 & 0.318 & 26.1 \\
elec & C2 & 100 & 19/1800 & 1.06 [0.39,2.11] & 13.2 & 0.086 & 0.266 & 22.2 \\
elec & C2 & 200 & 4/1800 & 0.22 [0.00,0.50] & 13.8 & 0.017 & 0.238$^\dagger$ & 20.2 \\
elec & C2 & 400 & 7/1800 & 0.39 [0.06,0.83] & 13.8 & 0.031 & 0.634$^\dagger$ & 54.2 \\
\midrule
rialto & C1 & 25 & 24/1800 & 1.33 [0.67,2.17] & 13.1 & 0.110 & 0.482 & 53.2 \\
rialto & C1 & 50 & 7/1800 & 0.39 [0.06,0.78] & 14.0 & 0.030 & 0.445$^\dagger$ & 54.2 \\
rialto & C1 & 100 & 13/1800 & 0.72 [0.17,1.56] & 16.7 & 0.046 & 0.257 & 33.2 \\
rialto & C1 & 200 & 7/1800 & 0.39 [0.11,0.72] & 19.3 & 0.021 & 0.201$^\dagger$ & 26.0 \\
rialto & C1 & 400 & 0/1800 & $<0.17$ & 24.0 & 0.000 & --- & --- \\
\midrule
rialto & C2 & 25 & 67/1800 & 3.72 [2.72,4.83] & 25.8 & 0.150 & 0.258 & 40.5 \\
rialto & C2 & 50 & 40/1800 & 2.22 [1.44,3.11] & 26.1 & 0.089 & 0.342 & 53.8 \\
rialto & C2 & 100 & 9/1800 & 0.50 [0.11,1.00] & 25.4 & 0.020 & 0.312 & 49.1 \\
rialto & C2 & 200 & 1/1800 & 0.06 [0.00,0.17] & 25.3 & 0.002 & 0.904$^\dagger$ & 141.6 \\
rialto & C2 & 400 & 0/1800 & $<0.17$ & 25.1 & 0.000 & --- & --- \\
\midrule
weather & C1 & 25 & 191/1800 & 10.61 [6.78,14.83] & 6.3 & 1.990 & 0.429 & 3.8 \\
weather & C1 & 50 & 104/1800 & 5.78 [3.78,7.67] & 7.1 & 0.950 & 0.172 & 5.1 \\
weather & C1 & 100 & 23/1800 & 1.28 [0.22,2.56] & 7.8 & 0.189 & 0.167 & 5.0 \\
weather & C1 & 200 & 19/1800 & 1.06 [0.39,1.94] & 8.1 & 0.149 & 0.208 & 6.2 \\
weather & C1 & 400 & 0/1800 & $<0.17$ & 8.0 & 0.000 & --- & --- \\
\midrule
weather & C2 & 25 & 62/1800 & 3.44 [1.94,5.06] & 5.9 & 0.701 & 0.379 & 11.2 \\
weather & C2 & 50 & 61/1800 & 3.39 [1.61,5.67] & 6.1 & 0.667 & 0.063 & 1.8 \\
weather & C2 & 100 & 15/1800 & 0.83 [0.11,2.11] & 6.8 & 0.145 & 0.282 & 8.6 \\
weather & C2 & 200 & 9/1800 & 0.50 [0.00,1.17] & 6.6 & 0.090 & 0.224$^\dagger$ & 6.6 \\
weather & C2 & 400 & 9/1800 & 0.50 [0.00,1.22] & 6.6 & 0.090 & 1.000$^\dagger$ & 29.3 \\
 
\bottomrule
\end{tabular}
\end{table}

\subsection{The exponent in two independent runs}\label{app:alpha}

\begin{table}[H]
\caption{Exponent $\alpha$ with 95\% seed-bootstrap intervals. ``Main'': the
main grid (block 500, 12 seeds). ``Second'': an earlier run (block 400,
3 datasets, 20 seeds, 27,000 deletions not in the main grid). The pre-registered
criterion required the per-boundary intervals to overlap on every shared series
(it held) and the spread of point estimates to stay below $3\times$ (it held
for the per-boundary model, $1.97\times$ and $2.28\times$, and failed for the
raw rate, $3.8\times$ and $3.4\times$, which we therefore do not
quote).}\label{tab:alpha}
\centering\small
\begin{tabular}{@{}lllllll@{}}
\toprule
data & pol. & per-boundary, main & per-boundary, second & raw, main & raw, second \\
\midrule
covtype & C1 & 0.75 [0.58, 0.94] & 0.56 [0.33, 0.85] & 0.39 [0.23, 0.58] & 0.37 [0.12, 0.66] \\
covtype & C2 & 1.00 [0.81, 1.22] & 0.94 [0.74, 1.18] & 0.93 [0.75, 1.14] & 0.95 [0.76, 1.19] \\
elec & C1 & 0.97 [0.71, 1.25] & 1.01 [0.75, 1.33] & 0.91 [0.64, 1.20] & 0.95 [0.69, 1.27] \\
elec & C2 & 1.15 [0.81, 1.58] & 1.27 [0.98, 1.64] & 1.19 [0.85, 1.63] & 1.23 [0.94, 1.61] \\
rialto & C1 & 0.97 [0.59, 1.50] & 0.93 [0.58, 1.99] & 0.76 [0.38, 1.29] & 0.86 [0.50, 1.32] \\
rialto & C2 & 1.48 [1.22, 1.86] & 0.86 [0.45, 1.41] & 1.49 [1.22, 1.85] & 0.85 [0.44, 1.39] \\
weather & C1 & 1.46 [1.17, 1.80] & --- & 1.32 [1.01, 1.71] & --- \\
weather & C2 & 0.90 [0.53, 1.34] & --- & 0.83 [0.48, 1.25] & --- \\
 
\bottomrule
\end{tabular}
\end{table}

\subsection{Stream-to-stream variability}\label{app:window}

Because three benchmarks have one window at block size 500, their seed
intervals do not measure variability across stretches of stream. We tested
this on covtype by giving each seed its own non-overlapping 30-block window
(``across'') versus a shared window (``within''). The pre-registered criterion
expected wider intervals across windows in a majority of the four cells; it
held in only one, so it fired. The shared window is atypical (exactly
class-balanced), and in the one cell where the across-window interval was wider
(C1, $n=400$) the within-window run had no events while the across-window mean
was 1.56\%. An interval computed on one stretch of stream therefore need not
cover another, and we describe all intervals for elec, weather and rialto as
within-stream.

\begin{table}[H]
\caption{Covtype, 30-block windows, 12 seeds: violation rate (\%) with 95\%
seed-bootstrap interval.}\label{tab:window}
\centering\small
\begin{tabular}{@{}lllll@{}}
\toprule
pol. & $n$ & within one window & across windows & across wider? \\
\midrule
C1 & 25 & 5.06 [2.94, 7.28] & 3.39 [1.61, 5.67] & no \\
C2 & 25 & 4.67 [2.50, 7.33] & 6.50 [4.44, 8.61] & no \\
C1 & 400 & 0 events ($<$0.17) & 1.56 [0.50, 2.72] & yes \\
C2 & 400 & 0.39 [0.00, 0.94] & 0.11 [0.00, 0.33] & no \\
 
\bottomrule
\end{tabular}
\end{table}

\subsection{Planted drift}\label{app:planted}

Each benchmark is shuffled globally to remove its natural drift and cut into
blocks of 500 rows with a fixed 100-row evaluation slab. Eleven changepoints
are placed at random blocks; each of the 12 regimes gets a random unit
direction $u$ and every row in it is shifted by $\delta u$ in standardised
units. A planted changepoint is recalled if a boundary lies within one step of
it; a boundary is precise if a planted changepoint lies within one step.
Chance precision is the precision of randomly placed boundaries at the planting
density. Grid: covtype and elec; C1 and C2; $n\in\{25,100,400\}$;
$\delta\in\{0,0.125,0.25,0.375,0.5,0.75,1\}$; 12 seeds; 100 deletions per
cell (100,800 deletions).

\subsection{Drift strength: the confirmatory test}\label{app:geom2}

We had hypothesised that the violation rate peaks at intermediate drift
strength. The test was committed before any test statistic was computed
(progress logs had shown unit counts and recall for some test-seed cells; the
test has no free parameter they could inform): on a second shift
geometry (a sparse mean shift on $\lceil d/10\rceil$ features, C1 only, fresh
seeds 100--129, 126,000 deletions), the peak location $\delta^\ast$ is
predicted from seeds 100--114 as the strength where recall crosses 0.5, and
$G=\mathrm{pb}(\delta^\ast)-\max(\text{endpoint values})$ of the per-boundary
rate is tested on seeds 115--129 (one-sided seed bootstrap, 5,000 resamples,
Holm). The test was first validated on permuted labels (at most 3 rejections
in 200 per series, threshold 18). The result is negative.

\begin{table}[H]
\caption{Confirmatory test for a rise-then-fall in drift strength.}\label{tab:geom2}
\centering\small
\begin{tabular}{@{}llllll@{}}
\toprule
data & $n$ & $\delta^\ast$ & $G$ (pp) & one-sided $p$ & rejected (Holm) \\
\midrule
covtype & 25 & \multicolumn{4}{l}{not testable: detector never resolves} \\
covtype & 100 & 0.75 & +0.011 & 0.43 & no \\
covtype & 400 & 0.375 & +0.020 & 0.17 & no \\
elec & 25 & 0.75 & -0.233 & 0.80 & no \\
elec & 100 & 0.375 & -0.119 & 0.90 & no \\
elec & 400 & 0.25 & +0.053 & 0.24 & no \\
 
\bottomrule
\end{tabular}
\end{table}

\subsection{Clustering-based sharding: details}\label{app:clusterdetails}

The corpus is a 5,193-article subset of the HuffPost News Category dataset
\citep{misra2022news}, represented by frozen 384-dimensional MiniLM sentence embeddings (the exact
checkpoint was not recorded in our pipeline), with a fixed split leaving 4,155 training articles.
Subjects are byline names with at least 2 training articles that pass a
person-name filter; 100 were drawn with a fixed seed. Labelled from the string
alone (by our AI assistant, after the results for most subjects had been
seen), 94 are people and 6 are publications or
brands. Restricted to the 94, the partition changed on 94 of 94 deletions in
five pipelines and 93 of 94 with frozen PCA and Lloyd; no pipeline separates
subject from placebo. Partitions are compared exactly:
``changed'' means the retained rows' labelling differs from the original one
restricted to them, up to relabelling; rows moved are counted after an optimal
one-to-one matching of labels; co-membership disagreement is the fraction of
retained pairs whose same-cluster relation flips. All GMM fits converged.

\subsection{Pre-registered criteria that fired}\label{app:prereg}

We list the criteria, written before the corresponding runs, that went against
a claim, and what we did:
(i) the raw-rate exponent's spread criterion (Table~\ref{tab:alpha}): only the
per-boundary exponent is quoted;
(ii) the stream-replication criterion (Table~\ref{tab:window}): intervals are
described as within-stream;
(iii) the rise-then-fall test (Table~\ref{tab:geom2}): no claim about drift
strength is made;
(iv) the detection check for C2 (\S\ref{sec:instruments}): C2 is described as a
loss-based policy, not a drift detector.

\section{Related work outside unlearning}\label{app:related}
\citet{wilms2022graphical} measure
how deleting an observation moves changepoints, without a deletion guarantee.
\citet{adrian2025stabilizing} stabilise model selection by returning a
\emph{set} of near-maximisers; a set of partitions cannot discharge SRE,
because it changes the deliverable. \citet{singh2026crywolf} reports
false-alarm behaviour of drift detectors under continuous monitoring.


\begin{thebibliography}{99}

\bibitem[{Adrian et~al.}(2025)]{adrian2025stabilizing}
M. Adrian, J. A. Soloff, and R. Willett,
\newblock Stabilizing Black-Box Model Selection with the Inflated Argmax,
\newblock \emph{Transactions on Machine Learning Research}, 2025.

\bibitem[{Alshabanah et~al.}(2025)]{alshabanah2025metalearn}
A. Alshabanah, K. Balasubramanian, and M. Annavaram,
\newblock Meta-Learn to Unlearn: Enhanced Exact Machine Unlearning in Recommendation Systems with Meta-Learning,
\newblock \emph{Proceedings on Privacy Enhancing Technologies}, 2025(4):696--711, 2025. doi:10.56553/popets-2025-0152.

\bibitem[{Bifet and Gavald{\`a}}(2007)]{bifet2007adwin}
A. Bifet and R. Gavald{\`a},
\newblock Learning from Time-Changing Data with Adaptive Windowing,
\newblock in \emph{Proceedings of the 2007 SIAM International Conference on Data Mining}, pp.~443--448, 2007.

\bibitem[{Blackard and Dean}(1999)]{blackard1999covtype}
J. A. Blackard and D. J. Dean,
\newblock Comparative Accuracies of Artificial Neural Networks and Discriminant Analysis in Predicting Forest Cover Types from Cartographic Variables,
\newblock \emph{Computers and Electronics in Agriculture}, 24(3):131--151, 1999.

\bibitem[{Bourtoule et~al.}(2021)]{bourtoule2021sisa}
L. Bourtoule, V. Chandrasekaran, C. A. Choquette-Choo, H. Jia, A. Travers, B. Zhang, D. Lie, and N. Papernot,
\newblock Machine Unlearning,
\newblock in \emph{2021 IEEE Symposium on Security and Privacy (SP)}, pp.~141--159, 2021.

\bibitem[{Brophy and Lowd}(2021)]{brophy2021dare}
J. Brophy and D. Lowd,
\newblock Machine Unlearning for Random Forests,
\newblock in \emph{Proceedings of the 38th International Conference on Machine Learning}, PMLR 139, pp.~1092--1104, 2021.

\bibitem[{Cao and Yang}(2015)]{cao2015forget}
Y. Cao and J. Yang,
\newblock Towards Making Systems Forget with Machine Unlearning,
\newblock in \emph{2015 IEEE Symposium on Security and Privacy (SP)}, pp.~463--480, 2015.

\bibitem[{Chen et~al.}(2022)]{chen2022grapheraser}
M. Chen, Z. Zhang, T. Wang, M. Backes, M. Humbert, and Y. Zhang,
\newblock Graph Unlearning,
\newblock in \emph{Proceedings of the 2022 ACM SIGSAC Conference on Computer and Communications Security (CCS)}, pp.~499--513, 2022.

\bibitem[{Cherapanamjeri et~al.}(2025)]{cherapanamjeri2025space}
Y. Cherapanamjeri, S. Garg, N. Rajaraman, A. Sekhari, and A. Shetty,
\newblock The Space Complexity of Learning-Unlearning Algorithms (extended abstract),
\newblock in \emph{Proceedings of the Thirty Eighth Conference on Learning Theory}, PMLR 291, pp.~1185--1193, 2025. Full version: arXiv:2506.13048.

\bibitem[{Elwell and Polikar}(2011)]{elwell2011weather}
R. Elwell and R. Polikar,
\newblock Incremental Learning of Concept Drift in Nonstationary Environments,
\newblock \emph{IEEE Transactions on Neural Networks}, 22(10):1517--1531, 2011.

\bibitem[{Ghazi et~al.}(2023)]{ghazi2023ticketed}
B. Ghazi, P. Kamath, R. Kumar, P. Manurangsi, A. Sekhari, and C. Zhang,
\newblock Ticketed Learning--Unlearning Schemes,
\newblock in \emph{Proceedings of the Thirty Sixth Conference on Learning Theory}, PMLR 195, pp.~5110--5139, 2023.

\bibitem[{Ginart et~al.}(2019)]{ginart2019making}
A. Ginart, M. Y. Guan, G. Valiant, and J. Zou,
\newblock Making {AI} Forget You: Data Deletion in Machine Learning,
\newblock in \emph{Advances in Neural Information Processing Systems 32}, pp.~3513--3526, 2019.

\bibitem[{Guo et~al.}(2026)]{guo2026islenet}
Q. Guo, W. Sun, Y. Wang, and W. Wang,
\newblock Spatial Entropy based Partitioning for Spatiotemporal Graph Unlearning,
\newblock in \emph{Proceedings of the 2026 SIAM International Conference on Data Mining (SDM)}, 2026.

\bibitem[{Gupta et~al.}(2021)]{gupta2021adaptive}
V. Gupta, C. Jung, S. Neel, A. Roth, S. Sharifi-Malvajerdi, and C. Waites,
\newblock Adaptive Machine Unlearning,
\newblock in \emph{Advances in Neural Information Processing Systems 34}, pp.~16319--16330, 2021.

\bibitem[{Harries}(1999)]{harries1999elec}
M. Harries,
\newblock {Splice-2} Comparative Evaluation: Electricity Pricing,
\newblock Technical report, School of Computer Science and Engineering, University of New South Wales, 1999.

\bibitem[{Huang et~al.}(2025)]{huang2025acu}
Y. Huang, J. Tang, K. Fan, H. Zhuang, A. Liu, T. Wang, Y. Liu, M. Dong, and H. Song,
\newblock Towards Efficient and Exact Forgetting Services in Pre-Trained-Model-based Continual Learning,
\newblock arXiv:2505.12239, 2025.

\bibitem[{Kushilevitz and Nisan}(1997)]{kushilevitz1997communication}
E. Kushilevitz and N. Nisan,
\newblock Communication Complexity,
\newblock Cambridge University Press, 1997.

\bibitem[{Losing et~al.}(2016)]{losing2016rialto}
V. Losing, B. Hammer, and H. Wersing,
\newblock {KNN} Classifier with Self Adjusting Memory for Heterogeneous Concept Drift,
\newblock in \emph{2016 IEEE 16th International Conference on Data Mining (ICDM)}, pp.~291--300, 2016.

\bibitem[{Lu et~al.}(2025)]{lu2025system}
L. Lu, A. Sekhari, and K. Sridharan,
\newblock System-Aware Unlearning Algorithms: Use Lesser, Forget Faster,
\newblock in \emph{Proceedings of the 42nd International Conference on Machine Learning}, 2025.

\bibitem[{Misra}(2022)]{misra2022news}
R. Misra,
\newblock News Category Dataset,
\newblock arXiv:2209.11429, 2022.

\bibitem[{Quan et~al.}(2026)]{quan2026exact}
Y. Quan, W. Wu, and G. Montana,
\newblock Exact Federated Continual Unlearning for Ridge Heads on Frozen Foundation Models,
\newblock in \emph{European Conference on Machine Learning and Principles and Practice of Knowledge Discovery in Databases (ECML-PKDD)}, 2026.

\bibitem[{Singh}(2026)]{singh2026crywolf}
R. S. Singh,
\newblock When Drift Detectors Cry Wolf: False Alarm Rates in Continuous {ML} Monitoring,
\newblock in \emph{ICLR 2026 Workshop on Monitoring ML Models Under Drift}, 2026.

\bibitem[{Suriyakumar and Wilson}(2022)]{suriyakumar2022algorithms}
V. M. Suriyakumar and A. C. Wilson,
\newblock Algorithms that Approximate Data Removal: New Results and Limitations,
\newblock in \emph{Advances in Neural Information Processing Systems 35}, pp.~18892--18903, 2022.

\bibitem[{Tavory et~al.}(2026)]{tavory2026qss}
A. Tavory, S. Gade, T. Sarig, N. Touitou, and I. Guy,
\newblock Exact Unlearning via Quantized Sufficient Statistics,
\newblock arXiv:2610.07197, 2026.

\bibitem[{Wilms et~al.}(2022)]{wilms2022graphical}
I. Wilms, R. Killick, and D. S. Matteson,
\newblock Graphical Influence Diagnostics for Changepoint Models,
\newblock \emph{Journal of Computational and Graphical Statistics}, 31(3):753--765, 2022.

\bibitem[{Xu et~al.}(2025)]{xu2025lmeraser}
J. Xu, Z. Wu, C. Wang, and X. Jia,
\newblock {LMEraser}: Large Model Unlearning via Adaptive Prompt Tuning,
\newblock in \emph{Proceedings of the 28th International Conference on Artificial Intelligence and Statistics}, PMLR 258, pp.~2026--2034, 2025.

\bibitem[{Yonekura et~al.}(2025)]{yonekura2025mobtext}
H. Yonekura, R. Ozeki, T. Amano, H. Rizk, and H. Yamaguchi,
\newblock {MobText-SISA}: Efficient Machine Unlearning for Mobility Logs with Spatio-Temporal and Natural-Language Data,
\newblock in \emph{Proceedings of the 33rd ACM International Conference on Advances in Geographic Information Systems (SIGSPATIAL)}, pp.~1186--1189, 2025.

\bibitem[{Yu et~al.}(2025)]{yu2025impossibility}
J. Yu, Y. He, A. Goyal, and S. Arora,
\newblock On the Impossibility of Retrain Equivalence in Machine Unlearning,
\newblock arXiv:2510.16629, 2025.

\end{thebibliography}
\end{document}